\documentclass[10pt,twocolumn,letterpaper]{article}

\usepackage{cvpr}      

\usepackage{graphicx}
\usepackage{amsmath}
\usepackage{amssymb}
\usepackage{booktabs}
\usepackage{placeins}
\usepackage{float}
\usepackage{multirow}
\usepackage{array}
\usepackage{cuted}
\usepackage{needspace}

\newcommand{\ms}{\ensuremath{\,\mathrm{ms}}}

\definecolor{cvprblue}{rgb}{0.21,0.49,0.74}
\usepackage[pagebackref,breaklinks,colorlinks,allcolors=cvprblue]{hyperref}

\def\confName{CVPR}
\def\confYear{2027}

\title{EdgeWAM: An Efficient One-Step World Action Model\\for Low-Cost Edge Device Manipulation}

\author{Dake Zhong$^{*}$ \quad Choo Sin Wai$^{*}$ \quad Jingye Zhang$^{*}$ \quad Zirong Ding \quad Guorui Song\\
Guocun Wang \quad Luyuan Zhang \quad Kangjie Chen \quad Minghao Yang \quad Siyao Xiao\\
Yuhong Zhang \quad Zhifang Liu \quad Haoqian Wang$^{\dagger}$\\
Tsinghua University\\
\texttt{zdk25@mails.tsinghua.edu.cn}\\
$^{*}$Equal contribution. \quad $^{\dagger}$Corresponding author.}

\makeatletter
\newcommand{\teaserblock}{%
\begin{center}
  \includegraphics[width=0.90\textwidth]{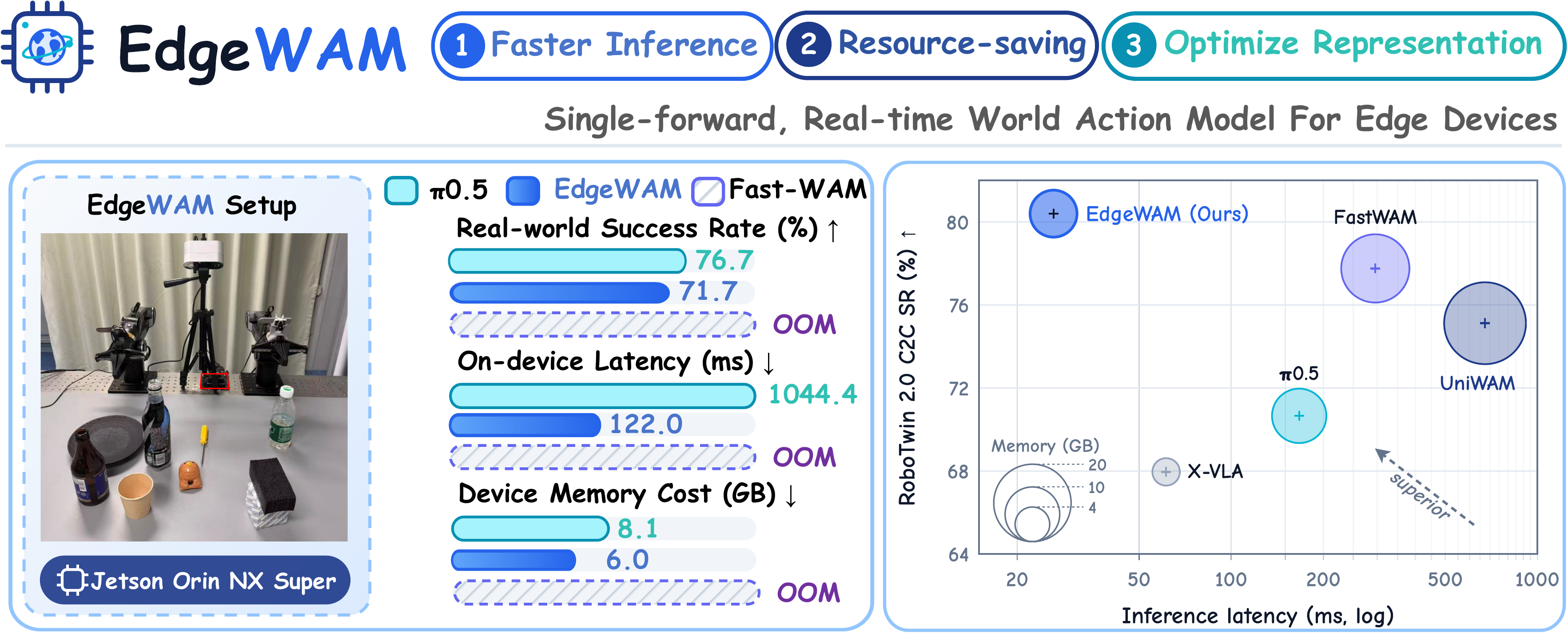}
\end{center}
\vspace{-6pt}
{\small Figure \thefigure:} {\small \textbf{EdgeWAM is a one-step, real-time world action model for edge
devices.} \textbf{Left}: real-world deployment on an NVIDIA Jetson Orin NX with an AgileX PiPER dual-arm
robot. EdgeWAM achieves a success rate comparable to $\pi_{0.5}$ with 8.6$\times$ lower
on-device latency and less memory, while Fast-WAM runs out of memory.
\textbf{Right}: success rate on RoboTwin~2.0 C2C(Clean-to-Clean) versus log scale inference latency, the bubble area indicates peak GPU memory. Right-panel latency and memory are measured on a
single H800 GPU with the text encoder excluded.\par}
\vspace{5pt}}
\refstepcounter{figure}\label{fig:teaser}%
\g@addto@macro{\@maketitle}{\teaserblock}
\makeatother

\begin{document}
\maketitle

\begin{abstract}
World Action Models (WAMs) built on pretrained video generation models inherit strong physical
priors, and usually outperform Vision-Language-Action (VLA) models on hard bimanual manipulation
tasks. However, the full-depth video backbone occupies a large amount of memory, and even after a
single forward, most of the remaining latency comes from the iterative denoising of
the action decoder, which makes deployment on low-cost edge devices almost impossible. To
address these problems, EdgeWAM revisits the necessary video backbone depth for action generation
tasks and keeps only the shallow backbone blocks. Then EdgeWAM reads every retained block with grouped
dynamic layer mixing, which shares the projection, attention and normalization of adjacent blocks,
so that the action-relevant representations of all remaining layers are effectively extracted for
action decoding.
Spatial perception is strengthened by a training-only supervision on a pseudo-RGB pointmap of the
current frame, adding neither parameters nor inference cost. A kinematics-aware one-step
decoder then replaces the ActionDiT and generates the whole action chunk in a single forward pass,
with a forward-kinematics pose loss that alleviates the isotropy of the joint-space supervision. EdgeWAM reaches 80.4\%
average success on RoboTwin~2.0 C2C, 98.9\% on LIBERO and 73.6\% on LIBERO-Plus. Notably, EdgeWAM performs real-world bimanual manipulation on a Jetson Orin NX at 122.0\,ms per
chunk with 6.0\,GB of memory, 8.6$\times$ faster than $\pi_{0.5}$.
\end{abstract}
\vspace*{-14pt}

\section{Introduction}
\label{sec:intro}

Video-generation-based world action models (WAMs) that explicitly predict future frames have
recently shown strong multi-task learning and in-distribution fitting capabilities in robotic
manipulation. Built end-to-end upon large-scale video generation priors, such models exploit
the rich physical knowledge acquired during pretraining to strengthen action generation, and
they generally outperform VLA-based manipulation policies on bimanual tasks that demand
spatial perception.

This paradigm, however, brings substantially larger computation and resource footprints. The
resulting policies can hardly provide real-time feedback, are almost undeployable on
compute-constrained edge devices, and are difficult to keep stable in realistic industrial
settings where network conditions fluctuate. Prior work has shown that a WAM can exploit the
internal representations shaped by joint video prediction during training to strengthen action
generation, and that multi-step video denoising can be skipped at inference
time~\cite{FastWAM,FasterWAM,FasterWAM2}, which improves the inference efficiency of WAMs. However,
our experiments reveal two key observations. \emph{(i)} The action module predicts actions from
the backbone representations, yet the deep representations, having been pretrained for
large-scale video generation, retain more video-related rendering information and are
therefore partly redundant for action generation. \emph{(ii)} We revisit the necessity of the
flow-matching action decoding module for building real-time WAMs: a single forward pass of the
video backbone is fast, but more than 80\% of the remaining compute bottleneck then lies in
the iterative denoising of the flow-matching action decoder, which still prevents real-time
control. This raises a question: how can we design a WAM that preserves
and enhances the spatial representations most important for action generation, generates
actions faster, and achieves stable real-time inference on edge devices?

We therefore propose \textbf{EdgeWAM}, a compact, efficient, one-step world action
model designed for edge deployment. As shown in Fig.~\ref{fig:teaser}, EdgeWAM is built on
three principles: resource saving, representation optimization and inference efficiency. We empirically quantify how many backbone blocks are redundant for action generation, and prune the redundant deeper blocks at inference time so that the model fits resource-constrained edge devices. We design a dynamic layer-mixing
mechanism with adjacent-layer parameter sharing to better extract the representations of the
video generation model, and we treat the pointmaps
corresponding to the video data as pseudo-RGB images and feed them into a frozen VAE to obtain
spatial supervision latents. This auxiliary objective implicitly injects the spatial
information required by action generation into the backbone, and adds no overhead at inference.
Finally, we discard the ActionDiT that requires multi-step denoising and use a kinematics-aware
one-step action decoder for fast action inference.

Our contributions are summarized as follows.
\begin{itemize}
  \item We revisit the necessity of flow-matching-based action decoding for real-time WAMs and
        the redundancy of video-backbone parameters with respect to action generation. We show
        that a WAM can be streamlined while its action-relevant representations are
        strengthened, and that a more efficient action decoder suffices for efficient action
        inference.
  \item EdgeWAM prunes action-irrelevant parameters at inference time, uses
        implicit spatial supervision to strengthen spatial representations, combines a more
        efficient and effective fusion-feature readout, and adopts a kinematics-aware one-step action decoder
        that generates the whole action chunk, jointly achieving resource saving, representation
        optimization and inference efficiency.
  \item We conduct extensive simulation and real-world experiments. In simulation, EdgeWAM
        reaches 80.4\% average success on RoboTwin~2.0 C2C, 98.9\% on LIBERO and 73.6\% on
        LIBERO-Plus without embodied pretraining, matching state-of-the-art WAMs. Deployed on a
        low-cost Jetson Orin NX with appropriate edge-side optimizations, it infers a whole action
        chunk in 122.0\,ms and occupies only 6.0\,GB of memory, bringing real-time WAM inference
        to a low-cost edge device.
\end{itemize}

\section{Related Work}
\label{sec:related}

\textbf{World action models.} In contrast to VLM-based VLA policies
\cite{OpenVLA,OpenVLAOFT,TurboVLA,GR00T,QwenVLA}, WAMs use video generation models as backbones
to capture scene dynamics and physical interaction for robot policies. Early work generates future
videos and infers actions from them~\cite{UniPi}. Video Prediction Policy~\cite{VPP}
instead conditions an action head on the intermediate features of a video diffusion model. WAMs
jointly model future video and actions in one network
\cite{UVA,UWM,Motus,XWAM,UniWAM,LingBotVA}, and are particularly strong on dual-arm
manipulation. Fast-WAM~\cite{FastWAM} shows that the benefit of joint video training survives
without test-time future generation: the backbone runs once, and a mixture-of-transformers
action expert denoises the action chunk. One follow-up keeps future conditioning but makes the
video-action interaction sparse, computing future representations once and reusing them across
denoising steps~\cite{FasterWAM}. Another shows that the action module need not be deep, attaching a
single-layer expert that reads the key/value pairs of all backbone layers~\cite{FasterWAM2}. A third
line decodes actions from a smaller frozen backbone~\cite{LightWAM}, and quantization has also been
applied to WAMs~\cite{QuantWAMs}. All of them still run the full-depth backbone. EdgeWAM asks how
many layers action generation actually
needs, discards the deep blocks at inference, and reads the retained blocks with a grouped,
parameter-shared readout.

\noindent\textbf{Multimodal policy learning.} Beyond RGB, policies exploit 3D cues either as
input~\cite{DP3,DiffuserActor,SpatialVLA}, or as a training
signal, by predicting
dense cues jointly with actions~\cite{DreamVLA}. In WAMs, geometry is usually an additional
generative modality: Flex-$\pi$~\cite{FlexPi} adds a pointmap stream, X-WAM~\cite{XWAM} a depth
branch with duplicated DiT blocks, and 4D-WAM~\cite{FourDWAM} a spatio-temporal trajectory
field. EdgeWAM uses geometry only as a training target, so it adds no input,
parameter or inference cost, while its gradient shapes the shallow blocks used for the action
readout.

\begin{figure*}[!t]
  \centering
  \includegraphics[width=0.95\textwidth]{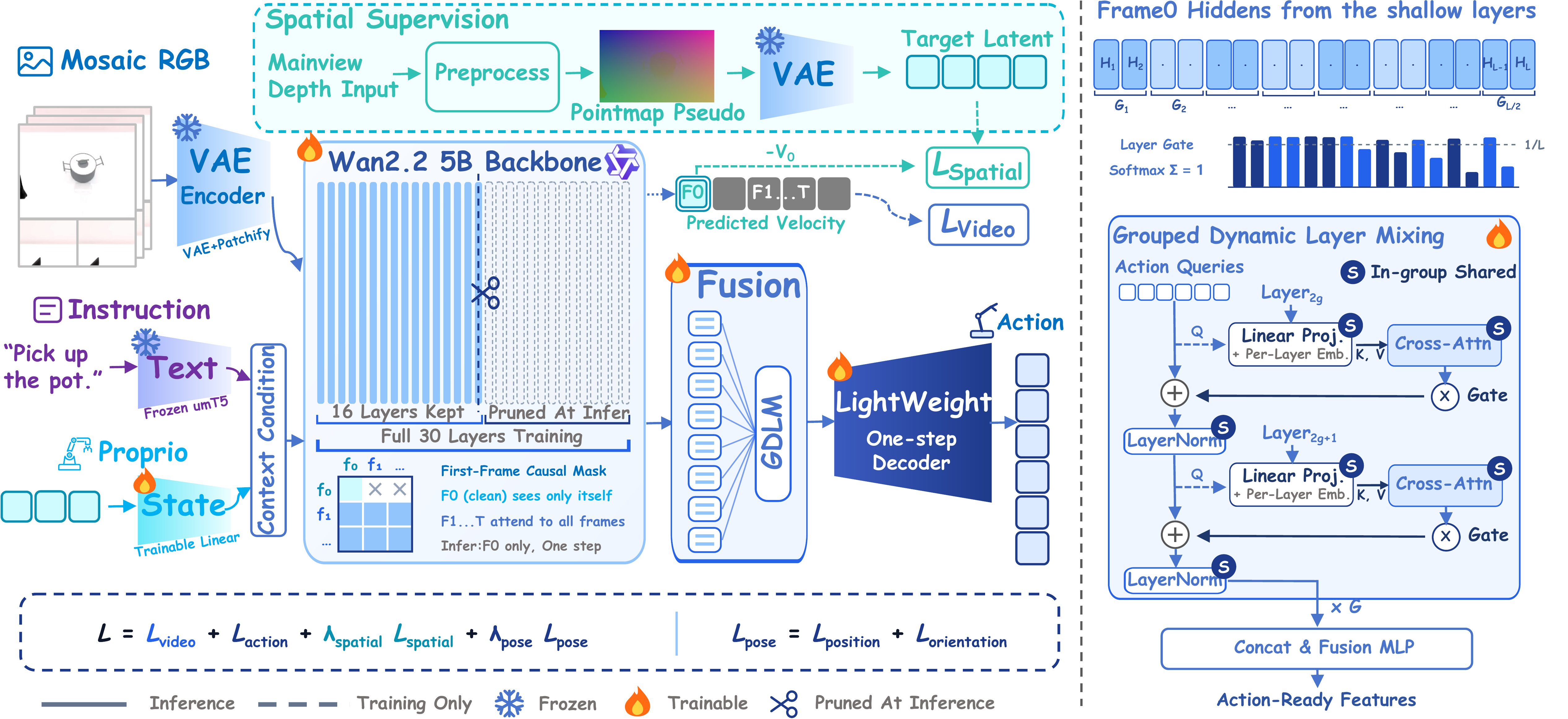}
  \caption{\textbf{Overview of EdgeWAM.}
\textbf{Left}: the multi-view observation is encoded by the frozen video VAE, and the
instruction and proprio state form the conditioning context of the Wan2.2-5B
video DiT. All 30 blocks are trained under a first-frame-causal mask, with the
video flow-matching loss on the noised future frames and a pointmap supervision on
the clean current frame. At inference, only the clean current
frame is processed once by the first 16 blocks. Grouped
dynamic layer mixing(GDLM) reads the retained blocks, and a lightweight one-step decoder
outputs the action chunk.
\textbf{Right}: grouped dynamic layer mixing. Action queries read the current-frame tokens of
every retained block. Adjacent blocks form a group that shares one projection,
cross-attention and LayerNorm. The group states are concatenated
and fused into action-ready features.}
  \label{fig:method}
\end{figure*}

\begin{figure}[t]
  \centering
  \includegraphics[width=0.95\columnwidth]{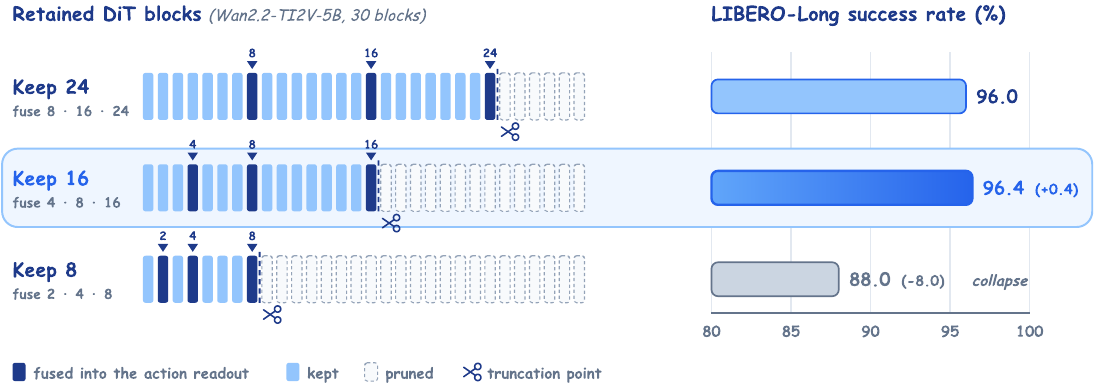}
  \caption{How many DiT blocks does action generation need? Retained blocks (solid) and fused
  readout layers (dark) for 24, 16 and 8 kept blocks, with the LIBERO-Long success rate on the
  right. Keeping 16 matches 24, while keeping 8 collapses.}
  \label{fig:depth}
\end{figure}

\noindent\textbf{Efficient and edge-device policies.} Prior work proposes compact
architectures~\cite{TinyVLA,SmolVLA,VLAAdapter,XVLA} and acceleration techniques such as action
tokenization~\cite{FAST}, parallel decoding~\cite{PDVLA}, early exit~\cite{DeeRVLA}, layer
skipping~\cite{MoLeVLA}, token/feature caching~\cite{EfficientVLA,VLACache} and low-bit
quantization~\cite{BitVLA}, together with consistency distillation and one-step diffusion for
generative action heads~\cite{ConsistencyPolicy,OneDP}. These techniques mostly target VLA
backbones, whereas WAMs built on large video DiTs remain far from the edge
budget. Fast-WAM, for instance, cannot run on a Jetson Orin NX. EdgeWAM combines backbone
truncation, a one-step action decoder and training-only spatial supervision, and runs in real
time on an NVIDIA Jetson Orin NX 16GB.

\section{Method}
\label{sec:method}

\noindent\textbf{Overview.} We propose EdgeWAM, a world action model designed for edge deployment, illustrated in
Fig.~\ref{fig:method}. Built on the video generation model Wan2.2-TI2V-5B~\cite{Wan}, EdgeWAM removes
the three obstacles that prevent a WAM from running on an edge device. First, to reduce the
memory usage, we revisit how many video backbone blocks action generation actually needs
(Sec.~\ref{sec:depth}) and keep only the shallow blocks at inference. Second, to preserve task
performance under this compact design, grouped dynamic layer mixing
(Sec.~\ref{sec:mix}) aggregates all retained blocks into features that can be decoded into
actions directly, while a training-only spatial supervision (Sec.~\ref{sec:spatial}) injects
action-beneficial spatial representations into the video backbone at no inference cost. Third, to
speed up inference on the edge, we replace the iterative denoising action expert with a lightweight
kinematic-aware one-step action decoder for continuous action inference (Sec.~\ref{sec:decode}).

EdgeWAM is trained end-to-end with
\begin{equation}
\mathcal{L}
  = \mathcal{L}_{\text{video}}
  + \mathcal{L}_{\text{action}}
  + \lambda_{\text{pose}}\,\mathcal{L}_{\text{pose}}
  + \lambda_{\text{spatial}}\,\mathcal{L}_{\text{spatial}},
\label{eq:total_loss}
\end{equation}
where $\mathcal{L}_{\text{video}}$ is the standard video flow-matching loss on the noised
future frames, the remaining terms are defined in Sec.~\ref{sec:spatial}
and Sec.~\ref{sec:decode}.

\subsection{Revisiting Video Backbone Depth}
\label{sec:depth}

The full depth of a video DiT is trained for video generation, which raises a natural question:
how many layers does action generation actually need from a pretrained video backbone? We
hypothesize that the shallow blocks build the scene and spatial representations shared by the
video-generation and action-generation objectives, whereas the deep blocks increasingly specialize
in the appearance and rendering details required for pixel-level generation, inspired by the analysis of REPA on image DiTs~\cite{REPA}. If action-relevant information is
already available in the shallow layers, actions can be generated from them directly, which
immediately reduces the memory pressure of deploying the model on an edge device.

We answer this question with a controlled probe on LIBERO-Long. Starting from
Wan2.2-TI2V-5B, we introduce Selective Layer Fusion (SLF), a simplified special case of the
grouped dynamic layer mixing of Sec.~\ref{sec:mix}, together with the lightweight kinematic-aware action
decoder of Sec.~\ref{sec:decode}, and sweep the number of retained blocks from 24 down to 8. As
shown in Fig.~\ref{fig:depth}, keeping 16 blocks performs slightly better than keeping 24, whereas
keeping 8 collapses. Action generation is thus sensitive to the shallow and middle layers of
the video generation model but tolerant of the deep ones, so pruning the deep blocks (layers 17--30 in
this work) yields memory savings and inference speed-ups while preserving performance.

\subsection{Grouped Dynamic Layer Mixing}
\label{sec:mix}

Sec.~\ref{sec:depth} shows that, to accelerate edge device inference, WAMs may retain only the
first $L$ blocks. The next question is how to turn the features of the retained blocks into
features that are most beneficial for action generation. In the probe of
Sec.~\ref{sec:depth} we use Selective Layer Fusion (SLF), which reads only a hand-picked subset
of layers and ignores the remaining ones. However, the ignored layers may also carry action-relevant
representations. We therefore propose \emph{Grouped Dynamic Layer Mixing} (GDLM), in which the
action queries read all retained layers and learn each layer's contribution, while adjacent
layers are grouped and share the feature projection, the cross-attention and other parameters,
keeping the readout lightweight.

\noindent\textbf{Per-layer input.} Let $\mathbf{H}_\ell\in\mathbb{R}^{N\times D}$ be the tokens produced
by the $\ell$-th retained DiT block on the clean current frame $f_0$, for $\ell=1,\dots,L$,
where $N$ is the number of tokens of that frame and $D$ the backbone width. We partition the
$L$ blocks into $G=L/m$ groups of $m$ adjacent blocks,
$\mathcal{G}_g=\{(g-1)m+1,\dots,gm\}$, and denote by $g(\ell)$ the group of block $\ell$. Each
group owns one projection $\mathrm{Proj}_{g(\ell)}$, shared by its $m$ blocks, and a learnable
layer embedding $\mathbf{e}_\ell\in\mathbb{R}^{d}$ distinguishes the blocks within a group:
\begin{equation}
\mathbf{K}_\ell = \mathrm{Proj}_{g(\ell)}\bigl(\mathbf{H}_\ell\bigr) + \mathbf{e}_\ell,
\qquad \mathbf{K}_\ell\in\mathbb{R}^{N\times d}.
\label{eq:mix_proj}
\end{equation}

\noindent\textbf{Layer gate.} Each block's contribution is modulated by a softmax
gate
\begin{equation}
\gamma_\ell = L\cdot\operatorname{softmax}(\mathbf{w})_\ell,\qquad \mathbf{w}\in\mathbb{R}^{L},
\label{eq:mix_gate}
\end{equation}
so that the blocks compete for a fixed budget ($\sum_\ell\gamma_\ell=L$). The factor $L$ and the
initialization $\mathbf{w}=\mathbf{0}$ make every initial gain equal to one, so training starts
from an ungated mixer.

\noindent\textbf{Progressive intra-group readout.} Inside group $g$, the learnable action queries
$\mathbf{Q}^{0}\in\mathbb{R}^{T\times d}$ are refined by the group's $m$ blocks in sequence,
sharing one cross-attention $\mathrm{CA}_g$ and one normalization
$\mathrm{LN}_g$:
\begin{samepage}
\begin{equation}
\begin{aligned}
\mathbf{Q}_g^{(0)} &= \mathbf{Q}^{0},\\
\mathbf{Q}_g^{(k)} &= \mathrm{LN}_g\bigl(\mathbf{Q}_g^{(k-1)} + \alpha_g\gamma_{\ell_k}
  \mathrm{CA}_g(\mathbf{Q}_g^{(k-1)},\mathbf{K}_{\ell_k})\bigr),
\end{aligned}
\label{eq:mix_update}
\end{equation}
where $\ell_k=(g-1)m+k$ is the $k$-th block of the group, $\alpha_g$ a learnable group-level
residual gate, and $\mathrm{CA}_g(\mathbf{Q};\mathbf{K})$ denotes cross-attention with query
matrix $\mathbf{Q}$ and with keys and values both equal to $\mathbf{K}$. Every block reads with
the queries refined by its predecessor, so the group state
$\mathbf{S}_g=\mathbf{Q}_g^{(m)}\in\mathbb{R}^{T\times d}$ aggregates the group's blocks
progressively.
\end{samepage}

\noindent\textbf{Group fusion.} The $G$ group states are concatenated along the channel dimension and
fused by a fusion MLP into the action-ready features consumed by the one-step action decoder
(Sec.~\ref{sec:decode}):
\begin{equation}
\mathbf{z} = \mathrm{MLP}_{\text{fusion}}\Bigl(\operatorname*{Concat}_{g\in G}
  \bigl(\mathbf{S}_g\bigr)\Bigr),\qquad \mathbf{z}\in\mathbb{R}^{T\times d}.
\label{eq:mix_fuse}
\end{equation}
Here $\mathrm{MLP}_{\text{fusion}}$ consists of a LayerNorm layer followed by two linear layers
with a GELU activation in between, projecting the concatenated features from $Gd$ to $d$
dimensions.

The group size $m$ trades readout capacity against the parameter count: $m=1$ gives every block
its own set of modules, and larger $m$ shares more. We use $m=2$ by default ($G=8$ for $L=16$).
Note that SLF, used in the probe of Sec.~\ref{sec:depth}, is exactly the special case of GDLM
with $m=1$ that reads only a specific subset of layers. Other group sizes and the comparison
with SLF are reported in Sec.~\ref{sec:ablation}.

\subsection{Training-Only Spatial Supervision}
\label{sec:spatial}

In EdgeWAM, action prediction relies entirely on the representation of the clean current frame
in the retained shallow layers, and high-precision manipulation requires these representations to carry a
stronger spatial perception, for instance an accurate sense of the small relative distance
between an object and the gripper. Inspired by GenCeption~\cite{GenCeption} and Flex-$\pi$~\cite{FlexPi}, we therefore supervise the
current-frame output, which receives no direct supervision from video prediction, with a dense spatial
objective given by a pointmap pseudo-RGB image, thereby injecting spatial information into the shared
representation during training. No additional parameter is introduced and no inference cost is
incurred, which suits edge deployment.

\noindent\textbf{Pointmaps as a pseudo-RGB target.} Given the metric depth map $z(u,v)$ of the main-view
current frame and the camera intrinsics $(f_x,f_y,c_x,c_y)$, we compute a valid-depth mask
$M(u,v)=\mathbb{I}[z_{\min}<z(u,v)<z_{\max}]$ that keeps only positions with valid depth, and
back-project each pixel into the camera coordinate frame with the pinhole model. The depth is taken
from the simulator during training and from a depth camera in the real-world experiments.
Each coordinate is clipped to a pre-defined range $[\mathbf{b}^{\min},\mathbf{b}^{\max}]$, which
covers the robot manipulation workspace while limiting the impact of far background on the
numerical resolution, and is then linearly mapped to $[-1,1]$ so that the three coordinates
serve as the three channels of an image. This pseudo-RGB pointmap
lies in the same numerical range as the RGB frames seen by the video VAE during pretraining. A
frozen VAE encoder $\mathcal{E}$ compresses it into the target latent
$\mathbf{Y}=\mathcal{E}(\mathbf{P})$. Expressing geometry in VAE latent space lets the backbone
predict it with the same output head and at the same resolution as video latents, without an
additional decoder.

\noindent\textbf{Prediction and loss.} Let $\hat{\mathbf{v}}$ be the velocity predicted by the video head
for all frames. We take the negated output at the clean frame $0$, restricted to the latent
region of the main view, $\hat{\mathbf{Y}}=-\hat{\mathbf{v}}_0|_{\text{main}}$, as the spatial
prediction. The loss is a masked latent MSE,
\begin{equation}
\mathcal{L}_{\text{spatial}}
  = \frac{\sum_{i}\, \tilde{M}_i\,\bigl\|\hat{\mathbf{Y}}_i-\mathbf{Y}_i\bigr\|_2^2}
         {C\sum_{i}\tilde{M}_i},
\label{eq:spatial_loss}
\end{equation}
where $i$ indexes latent positions, $C$ is the number of latent channels, and $\tilde{M}$ is the
pixel-level valid mask $M$ downsampled to the latent resolution by nearest interpolation, so
that the loss is computed only at positions with valid depth. Spatial supervision is used only
during training and adds no overhead at inference.

\noindent\textbf{How spatial supervision affects the action.} The action head reads only the retained
shallow blocks. During training, the spatial supervision instead uses the current-frame prediction
from the final block (block 30), which is removed at inference and thus adds no inference cost.
Because block 30 can access current-frame information from all preceding blocks under the first-frame
causal mask, the spatial loss back-propagates through the deep blocks into the retained shallow blocks
and encourages them to encode pointmap-relevant spatial information. This reuses the existing video
head and frozen VAE, adding no parameters. The ablation supports the pointmap target over depth, OOI
masks, and no supervision, and suggests better shallow representations for action, though we do not
claim geometric interpretability.

\subsection{Kinematics-Aware One-Step Action Decoding}
\label{sec:decode}

\begin{figure}[t]
  \centering
  \includegraphics[width=\columnwidth]{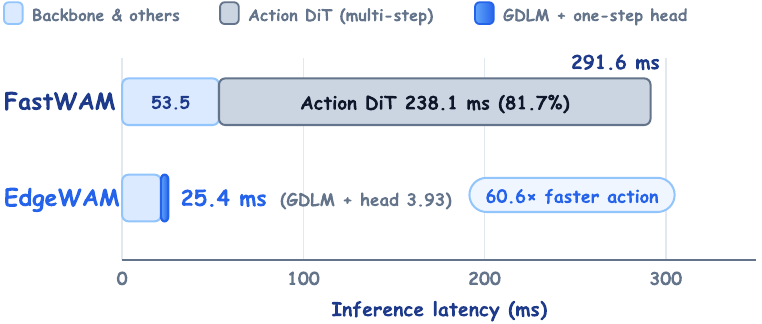}
  \caption{\textbf{Inference latency breakdown on LIBERO.}
In Fast-WAM, the multi-step ActionDiT accounts for 81.7\% of the inference latency.
EdgeWAM replaces it with grouped dynamic layer mixing and a kinematics-aware one-step decoder, which
together run 60.6$\times$ faster. Measured on a single H800 GPU (bf16, batch size 1,
eager PyTorch) with the umT5 text encoder excluded.}
  \label{fig:latency}
\end{figure}

Prior work~\cite{FastWAM} strengthens action generation by exploiting the internal
representations shaped by joint video prediction during training, and forwards the video
backbone only once at inference, which substantially reduces the action inference latency of a
WAM. The action module (ActionDiT) then becomes the dominant cost, because it still requires
multiple action denoising iterations. For example, in Fast-WAM the ActionDiT accounts for 238.1\,ms, 81.7\% of
the 291.6\,ms end-to-end latency (Fig.~\ref{fig:latency}). To speed up edge device inference, once
the action-ready features
$\mathbf{z}$ are obtained, EdgeWAM uses a lightweight MLP decoder that maps
$\mathbf{z}$ directly to continuous actions,
\begin{equation}
\hat{\mathbf{A}} = \mathrm{Linear}_2\bigl(\mathrm{GELU}\bigl(\mathrm{Linear}_1\bigl(
  \mathrm{LN}(\mathbf{z})\bigr)\bigr)\bigr)\in\mathbb{R}^{T\times d_a},
\label{eq:decoder}
\end{equation}
where $T$ is the prediction horizon and $d_a$ the action dimension.

\noindent\textbf{Supervision.} For bimanual tasks that use absolute joint-angle control, the
L1 loss in joint space is isotropic across joints and ignores kinematics. The end-effector error
is approximately $\mathbf{J}(\mathbf{q})\,\delta\mathbf{q}$, where $\mathbf{J}(\mathbf{q})$ is
the Jacobian and depends on the lever arm of each joint and on the current joint value. Take the
AgileX arm used in RoboTwin~2.0 as an example. For one representative configuration
$\mathbf{q}_{\text{pos}}$, a $1^\circ$ error of the shoulder pitch joint changes the end-effector position by
8.1\,mm, whereas the same $1^\circ$ error of the wrist roll joint only changes the end-effector
orientation and leaves its position unchanged, yet both incur exactly the same joint-space
loss. EdgeWAM therefore adds a forward-kinematics (FK) pose loss that compares the end-effector
poses computed by FK from the predicted joint angles $\hat{\mathbf{q}}$ and from the dataset joint
angles $\mathbf{q}$. Because both poses come from the same FK computation, the term introduces no
additional kinematic error, and the total action loss becomes
$\mathcal{L}_{\text{action}}+\lambda_{\text{pose}}\mathcal{L}_{\text{pose}}$ with
$\lambda_{\text{pose}}=0.2$. For
pose-native action spaces such as LIBERO's delta end-effector pose, $\mathcal{L}_{\text{action}}$
already provides pose supervision, so we set $\lambda_{\text{pose}}=0$.

\section{Experiments}
\label{sec:exp}

We verify that EdgeWAM accelerates inference and saves memory while maintaining competitive action performance, and that it can therefore be deployed on edge devices. We first evaluate action
performance, inference speed and memory usage on the RoboTwin~2.0~\cite{RoboTwin2},
LIBERO~\cite{LIBERO} and LIBERO-Plus~\cite{LIBEROPLUS} simulation benchmarks, then deploy EdgeWAM on
a Jetson Orin NX for real-world experiments, and finally ablate the contribution of each component
in a series of ablations.

\subsection{Implementation Details}
\label{sec:impl}

In all experiments, following Fast-WAM, we use the pretrained Wan2.2-5B as the backbone and
reuse its VideoDiT, umT5 text encoder and VAE encoder. RoboTwin~2.0 models are trained on 16
Alibaba PPU-ZW810E GPUs and LIBERO models on 8 of them, in bf16 without gradient clipping, with a
per-device batch size of 16, AdamW (learning rate $1\times10^{-4}$, weight decay $0.01$) and a
cosine schedule, and $\lambda_{\text{spatial}}=0.05$. All 30 backbone layers are trained, whereas
only 16 are kept at inference.

For RoboTwin~2.0 C2C we follow the official clean-to-clean setting with absolute joint-angle
control, and train on 50 demonstrations per task (2{,}500 clean episodes in total) for 15 epochs
with an action chunk size of 32, a $4\times$ temporal downsampling of video frames and
$\lambda_{\text{pose}}=0.2$. For LIBERO we use the delta EE pose control mode, train
for 10 epochs with an action chunk size of 8, and disable temporal downsampling. Further
implementation details are given in the supplementary material.
\paragraph{Baselines.}
We compare EdgeWAM with VLA policies, including $\pi_0$~\cite{pi0},
$\pi_{0.5}$~\cite{pi05} and X-VLA~\cite{XVLA}, and with WAMs policies, including X-WAM~\cite{XWAM}, UniWAM~\cite{UniWAM}, Fast-WAM~\cite{FastWAM},
Light-WAM~\cite{LightWAM} and Faster-WAM~\cite{FasterWAM}.
Success rates on RoboTwin~2.0 are taken from the official leaderboard, and those on
LIBERO from the original papers. On LIBERO-Plus, results for $\pi_{0.5}$ and Fast-WAM
are taken from Flex-$\pi$~\cite{FlexPi}, and the remaining baselines are re-evaluated
from their released checkpoints under the same corrected protocol.

\paragraph{Efficiency evaluation protocol.}

For simulation, efficiency is measured on a single H800 GPU with batchsize 1, bf16 and eager PyTorch. For real-world, efficiency is measured on a Jetson Orin NX with TensorRT FP16. Language inputs are pre-encoded and language preprocessing is excluded from the online latency. Latency is the mean over 200 repeated runs after 10 warm-up iterations, and peak memory is the nvidia-smi device memory. Further details are provided in the supplementary material.

\subsection{Simulation Evaluations}
\label{sec:sim}

\subsubsection{RoboTwin~2.0}
\label{sec:robotwin}

\noindent\textbf{Evaluation protocol.} We evaluate EdgeWAM on the RoboTwin~2.0 benchmark with NVIDIA H800 GPUs
following the official clean-to-clean protocol, and report the success rate over 100 rollouts
per task. All baseline results are taken from the official RoboTwin~2.0 leaderboard.

\begin{table*}[t]
  \centering
  \footnotesize
  \caption{RoboTwin~2.0 C2C success rates in \%. ``Emb.~PT'' marks
  whether the method uses embodied pretraining. Latency is measured with text embeddings
  pre-cached.}
  \label{tab:robotwin}
  \begin{tabular}{>{\raggedright\arraybackslash}m{1.3cm}
                  >{\raggedright\arraybackslash}m{3.05cm}        
                  *{2}{>{\centering\arraybackslash}m{1.55cm}}  
                  >{\centering\arraybackslash}m{2.50cm}        
                  >{\centering\arraybackslash}m{1.85cm}        
                  >{\centering\arraybackslash}m{1.85cm}}
    \toprule
    Type & Method & Emb. PT & Params & Latency & Memory & Avg SR. \\
    \midrule
    \multirow{3}{*}{VLA} & $\pi_0$     & $\checkmark$ & 3B   & 155.4\,ms & 9.4\,GB  & 46.4 \\
                         & $\pi_{0.5}$ & $\checkmark$ & 3B   & 166.7\,ms & 9.9\,GB  & 70.7 \\
                         & X-VLA       & $\checkmark$ & \textbf{0.9B} & 61.3\,ms  & \textbf{2.5\,GB}  & 68.0 \\
    \midrule
    \multirow{4}{*}{WAM} & X-WAM     & $\checkmark$ & 6.6B & 434.7\,ms & 17.0\,GB & 70.0 \\
                         & UniWAM    & $\checkmark$ & 8B   & 674.5\,ms & 22.3\,GB & 75.1 \\
                         & Fast-WAM   & $\times$     & 6B   & 295.6\,ms & 15.6\,GB & 77.8 \\
                         & \textbf{EdgeWAM} & $\times$ & 2.8B & \textbf{26.3\,ms} & 7.4\,GB & \textbf{80.4} \\
    \bottomrule
  \end{tabular}
\end{table*}

\noindent\textbf{Performance and efficiency.} Table~\ref{tab:robotwin} reports the RoboTwin~2.0 results.
EdgeWAM achieves 80.4\% average success over the 50 tasks, the best score in the table, and
outperforms the Fast-WAM baseline with a smaller model and faster inference. The gains
over UniWAM, $\pi_{0.5}$, X-WAM and X-VLA are 5.3\%, 9.7\%, 10.4\% and 12.4\%, respectively. In
terms of inference speed, with cached text encoding EdgeWAM reaches a 26.3\,ms latency, an
11.2$\times$ speed-up over Fast-WAM. These results show that EdgeWAM preserves strong performance
on hard bimanual tasks while reducing the memory usage and accelerating
inference.

\subsubsection{LIBERO}
\label{sec:libero}

\noindent\textbf{Evaluation protocol.} We evaluate on the four official LIBERO suites, namely LIBERO-Spatial,
LIBERO-Object, LIBERO-Goal and LIBERO-Long. We use PPU-ZW810E GPUs and follow the standard
LIBERO evaluation pipeline, and we report the success rate over 500 rollouts per suite.

\begin{table*}[t]
  \centering
  \footnotesize
  \caption{LIBERO success rates in \%. EdgeWAM uses 6.0\,GB and 25.4\,ms, the fastest among all listed methods.}
  \label{tab:libero}
  \setlength{\tabcolsep}{3.5pt}
  \begin{tabular}{>{\raggedright\arraybackslash}m{0.85cm}
                  >{\raggedright\arraybackslash}m{1.95cm}        
                  >{\centering\arraybackslash}m{1.1cm}          
                  >{\centering\arraybackslash}m{1.0cm}          
                  >{\centering\arraybackslash}m{1.5cm}          
                  >{\centering\arraybackslash}m{1.4cm}          
                  *{4}{>{\centering\arraybackslash}m{1.25cm}}
                  >{\centering\arraybackslash}m{1.25cm}}
    \toprule
    Type & Method & Emb. PT & Params & Latency & Memory & Spatial & Object & Goal & Long & Avg SR. \\
    \midrule
    \multirow{3}{*}{VLA} & $\pi_0$     & $\checkmark$ & 3B   & 139.3\,ms & 7.5\,GB  & 96.8 & 98.8 & 95.8 & 85.2 & 94.1 \\
                         & $\pi_{0.5}$ & $\checkmark$ & 3B   & 164.0\,ms & 7.9\,GB  & 98.8 & 98.2 & 98.0 & 92.4 & 96.9 \\
                         & X-VLA       & $\checkmark$ & \textbf{0.9B} & 68.9\,ms  & \textbf{2.6\,GB}  & 98.2 & 98.6 & 97.8 & 97.6 & 98.1 \\
    \midrule
    \multirow{4}{*}{WAM} & Fast-WAM   & $\times$ & 6B   & 291.6\,ms & 15.6\,GB & 98.2 & \textbf{100.0} & 97.0 & 95.2 & 97.6 \\
                         & LightWAM  & $\times$ & 2B   & 60.9\,ms  & 4.94\,GB & 98.2 & 99.6 & 97.8 & 93.0 & 97.2 \\
                         & FasterWAM & $\times$ & 6B   & 218.8\,ms & 12.57\,GB & \textbf{99.6} & 99.8 & 98.2 & 98.2 & \textbf{99.0} \\
                         & \textbf{EdgeWAM} & $\times$ & 2.8B & \textbf{25.4\,ms} & 6.0\,GB & 99.2 & 99.2 & \textbf{98.4} & \textbf{98.6} & 98.9 \\
    \bottomrule
  \end{tabular}
\end{table*}

\noindent\textbf{Performance and efficiency.} Table~\ref{tab:libero} reports the LIBERO results. EdgeWAM
reaches 98.9\% average success, second only to FasterWAM. On LIBERO-Long it achieves 98.6\%,
the best score in the table, surpassing Fast-WAM by 3.4\%, LightWAM by 5.6\%, $\pi_{0.5}$ by 6.2\% and X-VLA by 1.0\%, which reflects its capability on long-horizon tasks. With cached text encoding EdgeWAM
reaches a 25.4\,ms inference latency, faster than every method in the table. 
\subsubsection{LIBERO-Plus}
\label{sec:liberoplus}

\noindent\textbf{Evaluation protocol.} LIBERO-Plus applies controlled perturbations to LIBERO along
seven dimensions, namely camera viewpoint, robot initial state, language instruction, lighting,
background texture, sensor noise and object layout. We directly evaluate the
trained LIBERO checkpoint on PPU-ZW810E GPUs, without additional fine-tuning, following the corrected protocol
introduced by Flex-$\pi$, which fixes the incorrect language annotations of the affected
perturbation categories and otherwise keeps the official settings. We run one trial per task across
the four task suites for each perturbation category. Results for $\pi_{0.5}$ and Fast-WAM (marked
$^{\dagger}$) are taken from Flex-$\pi$, which re-evaluated the public checkpoints of these two
models under the same corrected protocol, and we evaluated the remaining baselines ourselves under
the same protocol.

\begin{table*}[t]
  \centering
  \footnotesize
  \caption{LIBERO-Plus results under the corrected Flex-$\pi$ protocol, without additional
  fine-tuning. $^{\dagger}$Results reported by Flex-$\pi$, the others are measured by us under the same protocol. Bold marks the best result among the WAMs without embodied pretraining, weighted by number of tasks.}
  \label{tab:liberoplus}
  \setlength{\tabcolsep}{2.5pt}
  \begin{tabular}{>{\raggedright\arraybackslash}m{0.7cm}
                  >{\raggedright\arraybackslash}m{2.4cm}        
                  >{\centering\arraybackslash}m{1.1cm}          
                  *{7}{>{\centering\arraybackslash}m{1.4cm}}     
                  >{\centering\arraybackslash}m{1.2cm}}          
    \toprule
    Type & Model & Emb. PT & Back. & Cam. & Lang. & Light & Layout & Robot & Noise & Avg SR. \\
    \midrule
    \multirow{2}{*}{VLA} & $\pi_{0.5}^{\dagger}$ & $\checkmark$ & 95.9 & 76.0 & 85.8 & 96.9 & 86.6 & 75.9 & 88.9 & 85.7 \\
                         & X-VLA      & $\checkmark$ & 95.1 & 21.5 & 70.8 & 97.3 & 69.1 & 87.6 & 58.7 & 69.0 \\
    \midrule
    \multirow{4}{*}{WAM} & Fast-WAM$^{\dagger}$ & $\times$ & 68.5 & 48.4 & 66.8 & 96.6 & 76.5 & 75.7 & 70.1 & 70.8 \\
                         & LightWAM   & $\times$ & 48.9 & \textbf{90.4} & 65.0 & 89.8 & 71.5 & 32.3 & 82.5 & 68.9 \\
                         & FasterWAM  & $\times$ & 62.7 & 67.2 & \textbf{93.4} & \textbf{96.9} & \textbf{81.4} & \textbf{80.4} & 80.2 & \textbf{80.4} \\
                         & \textbf{EdgeWAM} & $\times$ & \textbf{74.8} & 52.5 & 78.3 & 96.4 & 77.6 & 55.3 & \textbf{86.6} & 73.6 \\
    \bottomrule
  \end{tabular}
\end{table*}

\begin{table*}[t]
  \centering
  \footnotesize
  \caption{Real-world latency, memory usage and success rates on an NVIDIA Jetson Orin NX 16G.}
  \label{tab:real}
  \setlength{\tabcolsep}{5pt}
  \begin{tabular}{
                  >{\raggedright\arraybackslash}m{3.05cm}
                  >{\raggedright\arraybackslash}m{1.55cm}        
                  >{\centering\arraybackslash}m{1.30cm}
                  >{\centering\arraybackslash}m{2.55cm}
                  >{\centering\arraybackslash}m{2.50cm}        
                  >{\centering\arraybackslash}m{1.85cm}        
                  >{\centering\arraybackslash}m{1.85cm}}
    \toprule
    Method & Latency & Memory & Bottle to Plate & Stack Blocks & Pour Water & Avg SR. \\
    \midrule
    $\pi_{0.5}$ & 1044.4\,ms & 8.1GB & \textbf{75} & \textbf{90} & 65 & \textbf{76.7} \\
    \textbf{EdgeWAM}     & \textbf{122.0\,ms} & \textbf{6.0GB} & 60 & 80 & \textbf{75} & 71.7 \\
    \bottomrule
  \end{tabular}
\end{table*}

\begin{figure*}[t]
  \centering
  \includegraphics[width=0.99\textwidth]{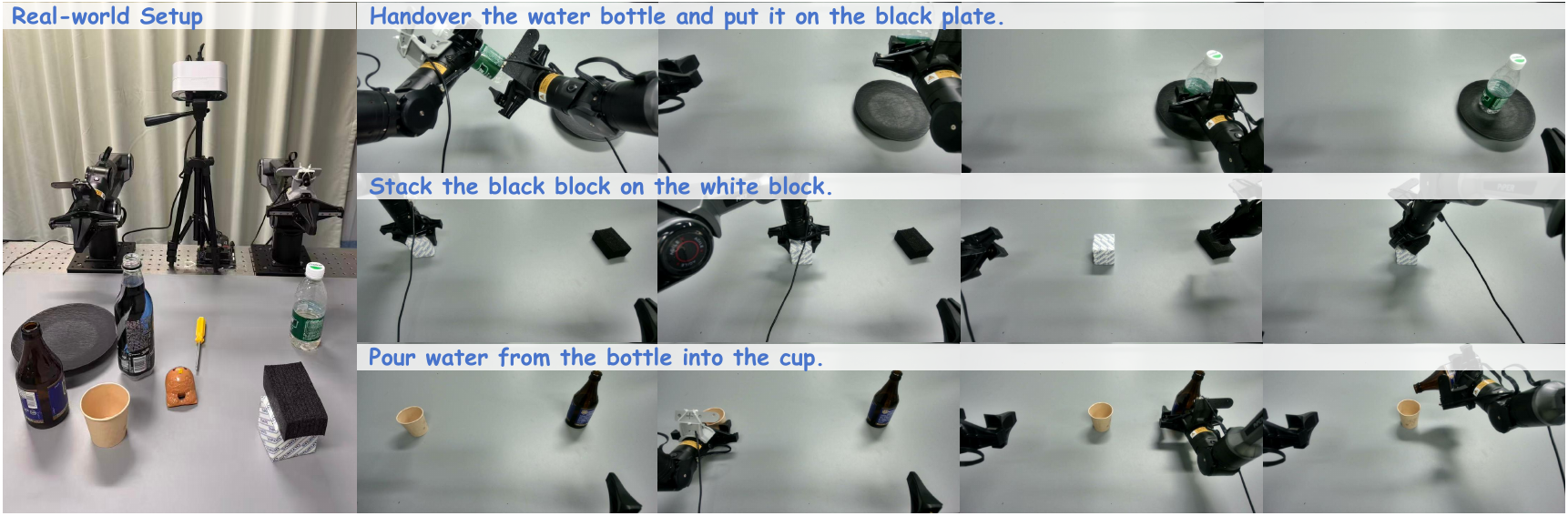}
  \caption{\textbf{Real-world setup and task rollout frames.} \textbf{Left}: the AgileX PiPER dual-arm platform
  with a fixed third-person Orbbec Femto Bolt camera, together with the objects used in the three tasks. \textbf{Right}:
  representative rollout frames of the three bimanual tasks and their language instructions, handover the water bottle and put it on the black plate (top), stack the black block on the white block (middle), and pour water from the bottle into the cup (bottom).}
  \label{fig:real}
\end{figure*}

\noindent\textbf{Performance and efficiency.} As shown in Table~\ref{tab:liberoplus}, without additional
fine-tuning EdgeWAM reaches 73.6\% average success on LIBERO-Plus, exceeding the Fast-WAM
baseline by 2.8\% and LightWAM by 4.7\%. It is the second-best WAM in table~\ref{tab:liberoplus}, trailing Faster-WAM by 6.8\% while running 8.6× faster. We hypothesize that the spatial supervision
(Sec.~\ref{sec:spatial}) binds the current-frame representation to the scene geometry and thus
improves robustness to perturbations such as background and layout changes.

\subsection{Real-World Edge-Device Deployment}
\label{sec:real}

\noindent\textbf{Evaluation protocol.} We evaluate EdgeWAM on three real-world bimanual manipulation tasks
with an AgileX PiPER dual-arm platform and an NVIDIA Jetson Orin NX 16G, as shown in
Fig.~\ref{fig:real}. For each task we
collect 50 trajectories for training, run 20 trials per task at inference, and compare with a
$\pi_{0.5}$ baseline. Both EdgeWAM and the $\pi_{0.5}$ baseline use an action chunk size of 32.
Table~\ref{tab:real} reports the success rates, the inference latency and
the memory usage of the three tasks. Deployment and latency measurement details are provided in the
supplementary material.

\noindent\textbf{Results.} As shown in Table~\ref{tab:real}, EdgeWAM is successfully deployed in the real
world on a low-cost Jetson Orin NX, achieving a lower memory usage and an approximately
8.6$\times$ inference speed-up over the $\pi_{0.5}$ baseline while staying close to its success
rate. These experiments demonstrate
the efficient inference capability of EdgeWAM in realistic edge scenarios.

\subsection{Ablation Studies}
\label{sec:ablation}

We ablate the three main components of EdgeWAM to clarify their effectiveness.

\noindent\textbf{Fusion style.}
As shown in Table~\ref{tab:fusion}, the $m=2$ GDLM readout performs best, SLF and the $m=4$ GDLM
are comparable, and the final-layer variant has the lowest success rate. To further compare SLF
with the $m=2$ GDLM, we run both on RoboTwin~2.0 C2C: the $m=2$ GDLM reaches 80.4\% average
success versus 75.6\% for SLF, indicating that the task success rate is closely tied to how
features are fused and read out. We hypothesize that GDLM extracts information from more layers
and therefore retains more action-relevant information, which pays off on the harder benchmarks
(LIBERO-Long and RoboTwin~2.0).
\begin{table}[H]
  \centering
  \footnotesize
  \caption{Fusion/readout design, parameter count, latency and LIBERO-Long success rate.}
  \label{tab:fusion}
  \begin{tabular}{
                  >{\raggedright\arraybackslash}m{2.35cm}        
                  >{\centering\arraybackslash}m{1.0cm}        
                  >{\centering\arraybackslash}m{1.15cm}        
                  >{\centering\arraybackslash}m{1.8cm}}
    \toprule
    Method & Fusion Params & Latency & LIBERO-Long \\
    \midrule
    Final layer (16th) & 10.0M & 21.8\,ms & 95.4 \\
    SLF (4, 8, 16)     & 26.8M & 23.9\,ms & 96.4 \\
    GDLM, $m=4$        & 35.2M & 24.5\,ms & 96.2 \\
    GDLM, $m=2$        & 68.8M & 25.4\,ms & \textbf{98.6} \\
    \bottomrule
  \end{tabular}
\end{table}

\noindent\textbf{Supervision type.}
As shown in Table~\ref{tab:supervision}, the two object-of-interest (OOI) variants substantially
reduce the success rate. We conjecture that a binary OOI mask lies outside the distribution of
the video VAE, so the encoded supervision target is unstable and damages the shared
representation. Using depth or pointmaps directly as the auxiliary supervision performs better
than no supervision, and pointmaps perform better than depth, which we attribute to the more
explicit 3D information in the pointmap target, which helps on high-precision manipulation.

\begin{table}[H]
  \centering
  \footnotesize
  \caption{Ablation on the spatial supervision target.}
  \label{tab:supervision}
  \begin{tabular}{
                  >{\raggedright\arraybackslash}m{4.55cm}        
                  >{\centering\arraybackslash}m{1.8cm}        
                  }
    \toprule
    Spatial supervision type & LIBERO-Long \\
    \midrule
    w/o supervision      & 96.6 \\
    w/ depth             & 97.4 \\
    w/ OOI mask          & 92.0 \\
    w/ OOI mask + depth  & 94.0 \\
    EdgeWAM & \textbf{98.6} \\
    \bottomrule
  \end{tabular}
\end{table}

\noindent\textbf{Pose supervision.}
As shown in Table~\ref{tab:pose}, EdgeWAM with FK pose supervision outperforms the variant
without it by 3.6\% on RoboTwin~2.0, indicating that the FK pose term is an effective
auxiliary supervision that alleviates the isotropy of the joint-space loss.

\begin{table}[H]
  \centering
  \footnotesize
  \caption{Ablation on the FK pose supervision in the action decoder.}
  \label{tab:pose}
  \begin{tabular}{
                  >{\raggedright\arraybackslash}m{4.05cm}        
                  >{\centering\arraybackslash}m{2.3cm}        
                  }
    \toprule
    Method & RoboTwin~2.0 C2C \\
    \midrule
    w/o FK EEF pose supervision & 76.8 \\
    EdgeWAM              & \textbf{80.4} \\
    \bottomrule
  \end{tabular}
\end{table}

\section{Conclusion}
\label{sec:conclusion}
We presented EdgeWAM, a compact one-step world action model for edge deployment. A depth probe
shows that action generation needs only about half of a pretrained video backbone, and that keeping
16 of the 30 blocks is no worse than keeping 24. Reading all retained blocks with grouped
dynamic layer mixing, rather than a few hand-picked ones, keeps the action-relevant representation
of the truncated backbone. A training-only pointmap objective strengthens its spatial content at no
inference cost, and a kinematics-aware one-step decoder with a forward-kinematics pose loss removes
the iterative action denoising that occupies most of the remaining latency. EdgeWAM reaches 80.4\%
on RoboTwin~2.0 C2C, 98.9\% on LIBERO and 73.6\% on LIBERO-Plus while being 11.2$\times$ faster
than Fast-WAM, and runs real-world dual-arm manipulation on a Jetson Orin NX at 122.0\,ms per chunk
with 6.0\,GB, 8.6$\times$ faster than $\pi_{0.5}$. Future work will extend EdgeWAM to dynamic
manipulation, where objects keep moving while the policy computes, and low latency therefore
becomes critical.

\section*{LLM Usage Statement}
\label{sec:llm}
We used Anthropic Claude for four of the aspects reported in our submission,
at the \emph{assist} level except for code (generate). (i)~\emph{Writing and editing.} We used LLM assistants to
polish author-produced text, improve its organization, and help with \LaTeX{} formatting. (ii)~\emph{Related
work and citations.} LLM assistants helped draft and restructure the related-work discussion and the
associated citation lists. (iii)~\emph{Code and implementation.} LLM assistants
generated parts of the training and evaluation code, which the authors reviewed, tested against the
reported settings, and integrated into the released pipeline. (iv)~\emph{Experiments.} LLM assistants
helped summarize experiment records produced by the authors for presentation in the manuscript. The
research ideas, hypotheses, claims and conclusions, the experimental design and its analysis, all figures
and visual material, and all data were produced by the authors without LLM involvement. We did not
submit the manuscript to any LLM service for reviewer-style feedback. The authors take full
responsibility for all submitted content, including text, claims and artifacts produced with LLM
assistance, and visually inspected every affected page before submission.

\section*{Appendix}
\appendix
\setcounter{table}{0}
\setcounter{figure}{0}
\renewcommand{\thetable}{A\arabic{table}}
\renewcommand{\thefigure}{A\arabic{figure}}

\section{Additional Ablations}
\label{sec:extra-ablations}

All additional ablations use LIBERO-Long and follow the main-paper protocol. Each
task uses 50 rollouts. Tasks 4, 6 and 8 account for most
of the differences, so we report the full ten-task breakdown.

{
\noindent\textbf{Task identifiers.}
The indices are zero-based. Task~4 is ``Put the white mug on the left plate and
put the yellow and white mug on the right plate''. Task~6 is ``Put the white mug on
the plate and put the chocolate pudding to the right of the plate''. Task~8 is ``Put
both moka pots on the stove''. Tasks~4 and~6 require precise mug-to-plate alignment,
and task~8 requires high-precision grasping of the small moka-pot handles.
\par}

\subsection{GDLM with 24 Retained Layers}
\label{sec:depth-24}

The main paper selects the 16-block budget with an SLF depth probe and then fixes
this budget for all GDLM experiments. To check that this choice is not an artifact
of SLF, we additionally train a 24-block GDLM variant with the same recipe, using
the same GDLM design. If the extra 17--24 blocks provided useful action
information, GDLM24 should match or exceed the 16-block model. Instead, GDLM24
reaches 97.2\% average success, below 98.6\%, with task 6 dropping from 96\% to
88\%. The extra blocks therefore add learnable components and optimization burden
without improving the action-facing representation. This mirrors the SLF probe and
shows that the 16-block choice remains valid when the readout is changed from SLF
to GDLM.

\subsection{Action Decoder: MLP versus ActionDiT}
\label{sec:actiondit}

We replace only the action decoder with a single-block flow-matching ActionDiT decoder. It takes the same GDLM features \(C\) and a noised action
chunk \(A_\sigma\), and predicts the flow velocity. The
block applies self-attention over the action tokens and cross-attention to
the action-ready features. 
Table~\ref{tab:extra-depth-decoder} shows that this ActionDiT reaches only 82.0\%
average success, with 68\%, 82\% and 56\% on tasks 4, 6 and 8. In contrast, the
one-step MLP reaches 98.6\% and is faster. The MLP decoder is therefore both more
accurate and faster in this setting, and EdgeWAM uses it as the action decoder.

\begin{strip}
  \centering
  \footnotesize
  \setlength{\tabcolsep}{2.8pt}
  \captionof{table}{LIBERO-Long per-task success rates (\%) for retained depth and action
  decoder variants. GDLM24 keeps 24 blocks. ActionDiT uses a single-block, 10-step
  flow-matching decoder. EdgeWAM is the full 16-block model with the one-step MLP
  decoder.}
  \label{tab:extra-depth-decoder}
  \begin{tabular*}{\textwidth}{@{\extracolsep{\fill}}l*{10}{c}c@{}}
    \toprule
    Method & 0 & 1 & 2 & 3 & 4 & 5 & 6 & 7 & 8 & 9 & Avg. \\
    \midrule
    EdgeWAM-GDLM24 & 100 & 96 & 100 & 96 & 98 & 100 & 88 & 100 & 96 & 98 & 97.2 \\
    EdgeWAM-ActionDiT & 86 & 96 & 90 & 94 & 68 & 94 & 82 & 90 & 56 & 64 & 82.0 \\
    EdgeWAM & 98 & 100 & 100 & 96 & 100 & 100 & 96 & 100 & 100 & 96 & \textbf{98.6} \\
    \bottomrule
  \end{tabular*}
\end{strip}

\subsection{Group Size in GDLM}
\label{sec:group-size}

GDLM shares parameters, including projection and cross-attention, across adjacent
blocks to reduce fusion parameters and latency. The number of layers per group,
$m$, controls the sharing strength. Larger $m$ uses fewer parameters and lower
latency but loses layer-specific capacity, while smaller $m$ preserves capacity at
higher cost. We sweep all powers of two from $m=1$ to $m=16$ while keeping
the 16 retained blocks and the rest of the model fixed. Table~\ref{tab:extra-group}
shows that $m=2$ is clearly best at 98.6\%. All other settings cluster around
96.0--96.4\%. Grouping too many layers ($m=16$ or $m=8$) combines layers with
lower feature similarity, while $m=1$ removes sharing entirely and doubles the number
of learnable readout parameters. The default $m=2$ corresponds to eight groups of
two adjacent blocks, which matches the residual adjacency of the video backbone.

\begin{strip}
  \centering
  \footnotesize
  \setlength{\tabcolsep}{2.8pt}
  \captionof{table}{LIBERO-Long per-task success rates (\%) for different numbers of layers
  per GDLM group. $m=2$ is the default used by EdgeWAM.}
  \label{tab:extra-group}
  \begin{tabular*}{\textwidth}{@{\extracolsep{\fill}}l*{10}{c}c@{}}
    \toprule
    Layers per group $m$ & 0 & 1 & 2 & 3 & 4 & 5 & 6 & 7 & 8 & 9 & Avg. \\
    \midrule
    $m=16$ & 98 & 94 & 100 & 100 & 98 & 100 & 88 & 96 & 90 & 96 & 96.0 \\
    $m=8$  & 100 & 98 & 98 & 100 & 98 & 100 & 82 & 100 & 88 & 96 & 96.0 \\
    $m=4$  & 98 & 100 & 98 & 100 & 92 & 100 & 86 & 100 & 90 & 98 & 96.2 \\
    $m=2$  & 98 & 100 & 100 & 96 & 100 & 100 & 96 & 100 & 100 & 96 & \textbf{98.6} \\
    $m=1$  & 98 & 94 & 100 & 100 & 98 & 100 & 88 & 96 & 90 & 96 & 96.4 \\
    
    \bottomrule
  \end{tabular*}
\end{strip}

\subsection{Video Co-Training and Spatial Supervision}
\label{sec:video-spatial}

Main-paper Table~6 already ablates the spatial supervision target. Its ``w/o
supervision'' row is the video-only 96.6\% setting, denoted Action + video below.
We add the complementary controls, action only and action plus spatial without
video co-training.

We isolate the two training signals that shape the action relevant representation.
Action only mode disables both the video and spatial losses. Action + spatial mode
adds the pointmap objective but disables video co-training. Action + video mode
enables video co-training but disables spatial supervision. EdgeWAM uses both.
Table~\ref{tab:extra-objectives} shows that video co-training is the main driver,
it raises average success from 85.4\% to 96.6\%. Spatial supervision adds a further
2.0 points on top of video co-training, with the largest gains on tasks 4, 6 and
8. The two signals are complementary. Video co-training provides dense supervision
for the overall spatial representation, while the pointmap objective supplies
fine-grained spatial perception that video reconstruction alone does not
emphasize.

\begin{strip}
  \centering
  \footnotesize
  \setlength{\tabcolsep}{2.8pt}
  \captionof{table}{LIBERO-Long per-task success rates (\%) for training objective
  combinations. EdgeWAM uses both video and spatial objectives.}
  \label{tab:extra-objectives}
  \begin{tabular*}{\textwidth}{@{\extracolsep{\fill}}l*{10}{c}c@{}}
    \toprule
    Method & 0 & 1 & 2 & 3 & 4 & 5 & 6 & 7 & 8 & 9 & Avg. \\
    \midrule
    Action only & 96 & 96 & 90 & 92 & 66 & 100 & 76 & 96 & 52 & 90 & 85.4 \\
    Action + spatial & 90 & 100 & 100 & 100 & 70 & 94 & 94 & 94 & 52 & 96 & 89.0 \\
    Action + video & 98 & 98 & 96 & 100 & 94 & 100 & 86 & 100 & 96 & 98 & 96.6 \\
    EdgeWAM & 98 & 100 & 100 & 96 & 100 & 100 & 96 & 100 & 100 & 96 & \textbf{98.6} \\
    \bottomrule
  \end{tabular*}
\end{strip}

\subsection{Training with Retained Layers Only}
\label{sec:direct-16}

A natural alternative is to train only the 16 retained blocks instead of training
the full-depth model and pruning at inference. This variant keeps video co-training
enabled and attaches the video output head directly to block 15, the last retained
block, but disables spatial supervision. Table~\ref{tab:extra-direct} compares it
with the Action + video baseline, which also disables spatial supervision. The
16-layer model reaches only 92.2\% average success, compared with 96.6\% for
Action + video, with the largest degradation on tasks 4 and 8. Training only the
retained blocks forces the video head to consume block-15 features that are far from
the full-depth pretrained distribution, which damages the representation at the
beginning of training. The full-depth pretraining stage is therefore important for
preserving the video prior before deployment-time truncation.

\begin{strip}
  \centering
  \footnotesize
  \setlength{\tabcolsep}{2.8pt}
  \captionof{table}{LIBERO-Long per-task success rates (\%) for training only the
  retained 16 layers. The 16-layer variant keeps video co-training enabled and
  attaches the video output head to block 15; both variants disable spatial
  supervision.}
  \label{tab:extra-direct}
  \begin{tabular*}{\textwidth}{@{\extracolsep{\fill}}l*{10}{c}c@{}}
    \toprule
    Method & 0 & 1 & 2 & 3 & 4 & 5 & 6 & 7 & 8 & 9 & Avg. \\
    \midrule
    16-layer training & 98 & 96 & 92 & 98 & 80 & 100 & 82 & 98 & 82 & 96 & 92.2 \\
    Action + video & 98 & 98 & 96 & 100 & 94 & 100 & 86 & 100 & 96 & 98 & \textbf{96.6} \\
    \bottomrule
  \end{tabular*}
\end{strip}

\section{Forward-Kinematics Pose Auxiliary Loss}
\label{sec:fk-pose-loss}

For RoboTwin training, the action is a 14-dimensional absolute joint command
consisting of two 7-dimensional arms. Each arm contains six revolute-joint angles
and one gripper command:
\begin{equation}
  \mathbf{a} = \left[a_{0},\ldots,a_{13}\right].
\end{equation}
Only the 12 revolute-joint dimensions are used by the forward-kinematics loss:
\begin{equation}
  \mathcal{J} = \left\{0,1,2,3,4,5,\,7,8,9,10,11,12\right\}.
\end{equation}
The two gripper dimensions are excluded from the kinematics.

The normalized joint command is de-normalized using the training action
statistics:
\begin{equation}
  q_j = q_j^{\min} + \frac{a_j+1}{2}\left(q_j^{\max}-q_j^{\min}\right),
  \qquad j\in\mathcal{J}.
\end{equation}
The target uses exactly the same transformation.

For arm $a\in\{1,2\}$, the six joint angles are mapped to an end-effector (EEF)
position and rotation using a differentiable forward-kinematics function:
\begin{equation}
  \left(\hat{\mathbf{p}}_a,\hat{\mathbf{R}}_a\right)
  = \operatorname{FK}\left(\hat{\mathbf{q}}_a\right),
  \qquad
  \left(\mathbf{p}_a,\mathbf{R}_a\right)
  = \operatorname{FK}\left(\mathbf{q}_a\right).
\end{equation}
Both prediction and target use the same FK chain, so no separate EEF pose labels
are required.

The position loss for arm $a$ is the mean absolute error over the three Cartesian
coordinates:
\begin{equation}
  e^{\mathrm{pos}}_a
  = \frac{1}{3}\sum_{d=1}^{3}\left|\hat{p}_{a,d}-p_{a,d}\right|.
\end{equation}

The orientation loss uses the geodesic angle between the predicted and target
rotation matrices, $\epsilon=10^{-7}$:
\begin{equation}
  e^{\mathrm{ori}}_a
  = 2\arcsin\left[\min\left(1-\epsilon,\,
  \frac{\left\|\hat{\mathbf{R}}_a-\mathbf{R}_a\right\|_F}{2\sqrt{2}}\right)\right].
\end{equation}
Compared with the trace-based formulation, this representation has a stable
derivative near zero rotation error.

Let $N$ denote the number of action tokens in a minibatch. The position and
orientation losses are
\begin{equation}
  \mathcal{L}_{\mathrm{pos}}
  = \frac{1}{N}\sum_{i=1}^{N}\sum_{a=1}^{2}e^{\mathrm{pos}}_{i,a},
  \qquad
  \mathcal{L}_{\mathrm{ori}}
  = \frac{1}{N}\sum_{i=1}^{N}\sum_{a=1}^{2}e^{\mathrm{ori}}_{i,a}.
\end{equation}

The pose auxiliary objective is
\begin{equation}
  \mathcal{L}_{\mathrm{pose}}
  = \mathcal{L}_{\mathrm{pos}}+\mathcal{L}_{\mathrm{ori}}.
\end{equation}

With $\lambda_{\mathrm{pose}}=0.2$, The final training objective is
\begin{equation}
  \mathcal{L} =\mathcal{L}_{\mathrm{video}}
  + \mathcal{L}_{\mathrm{action}} 
  + \lambda_{\mathrm{spatial}}\mathcal{L}_{\mathrm{spatial}} 
  + \lambda_{\mathrm{pose}}\mathcal{L}_{\mathrm{pose}}.
\end{equation}

\section{Training Details}
\label{sec:training-details}

All experiments freeze the Wan VAE and text encoder during policy training. The
text encoder is not loaded into the training process; cached T5 embeddings are
used instead. The Wan DiT backbone and the action branch are trained with BF16
mixed precision. Tables~\ref{tab:libero-data}--\ref{tab:robotwin-opt} list the
data and optimization settings for LIBERO and RoboTwin.

\subsection{LIBERO}
\label{sec:training-details-libero}

LIBERO uses the main and left wrist views packed into a $224\times448$ image,
nine video frames, and an action chunk of eight. The first six action dimensions
are delta end-effector commands and the gripper dimension is absolute. We train
for 10 epochs with AdamW at \(1.0\times10^{-4}\) and a 5\% linear warmup followed
by cosine decay, using a global batch of 128 on eight GPUs, and set
\(\lambda_{\mathrm{pose}}=0\).

\begin{table}[H]
  \centering
  \footnotesize
  \caption{LIBERO data configuration.}
  \label{tab:libero-data}
  \begin{tabular}{@{}>{\raggedright\arraybackslash}p{3.05cm}>{\raggedright\arraybackslash}p{4.25cm}@{}}
    \toprule
    Item & LIBERO configuration \\
    \midrule
    Training suites & spatial, object, goal, long \\
    Camera inputs & main + left wrist \\
    Per-camera resolution & $224\times224$ \\
    Packed image & $224\times448$, horizontal concatenation \\
    Video frames & 9 \\
    Action chunk & 8 \\
    Action video freq ratio & 1 \\
    Action/proprio dimensions & 7 / 8 \\
    Action normalization & min/max \\
    Action delta mask & first 6 dimensions; absolute gripper \\
    Proprio normalization & min/max \\
    Text context length & 128 \\
    Text encoder & cached, not loaded \\
    \bottomrule
  \end{tabular}
\end{table}

\begin{table}[H]
  \centering
  \footnotesize
  \caption{LIBERO optimization configuration.}
  \label{tab:libero-opt}
  \begin{tabular}{@{}>{\raggedright\arraybackslash}p{3.05cm}>{\raggedright\arraybackslash}p{4.25cm}@{}}
    \toprule
    Item & LIBERO configuration \\
    \midrule
    Optimizer & AdamW \\
    AdamW betas / epsilon & \((0.9,0.95)\) / \(10^{-8}\) \\
    Learning rate & \(1.0\times10^{-4}\) \\
    Weight decay & \(1.0\times10^{-2}\) \\
    LR schedule & 5\% linear warmup + cosine decay \\
    Eta min & \(1.0\times10^{-6}\) \\
    Gradient accumulation & 1 \\
    Per-GPU batch size & 16 \\
    Number of GPUs & 8 \\
    Global batch size & 128 \\
    Epochs & 10 \\
    Total optimizer steps & 21,680 \\
    Mixed precision & BF16 \\
    Random seed & 42 \\
    \(\lambda_{\mathrm{pose}}\) & 0 \\
    \bottomrule
  \end{tabular}
\end{table}

\subsection{RoboTwin}
\label{sec:training-details-robotwin}

RoboTwin uses the top and both wrist views, packed into a \(384\times320\) input,
with nine frames from a 33-frame window and an action chunk of 32. Actions are
14-dimensional absolute joint commands, min/max clipped to \([-1,1]\); proprioception
is z-score normalized. We train for 15 epochs with AdamW at \(1.0\times10^{-4}\) and
a 5\% linear warmup followed by cosine decay, with a global batch of 256 on 16 GPUs,
and set \(\lambda_{\mathrm{pose}}=0.2\).

\begin{table}[H]
  \centering
  \footnotesize
  \caption{RoboTwin data configuration.}
  \label{tab:robotwin-data}
  \begin{tabular}{@{}>{\raggedright\arraybackslash}p{3.05cm}>{\raggedright\arraybackslash}p{4.25cm}@{}}
    \toprule
    Item & RoboTwin 2.0 configuration \\
    \midrule
    Training dataset & Official RoboTwin 2.0 Clean \\
    Episodes  & 2,500 \\
    Train/validation episode split & \(99\%/1\%\) \\
    Camera inputs & top + left wrist + right wrist \\
    Raw camera resolution & \(240\times320\) \\
    Packed image & \(384\times320\) \\
    Video frames & 9, sampled from a 33-frame window \\
    Action chunk & 32 \\
    Action video freq ratio & 4 \\
    Action/proprio dimensions & 14 / 14 \\
    Action normalization & min/max, clipped to \([-1,1]\) \\
    Proprio normalization & z-score \\
    Text context length & 128 \\
    Text encoder & cached, not loaded \\
    \bottomrule
  \end{tabular}
\end{table}

The RoboTwin recipe uses train-only color jitter:
\begin{equation}
\begin{aligned}
  \text{brightness}&=0.2,\quad \text{contrast}=0.2,\\
  \text{saturation}&=0.2,\quad \text{hue}=0.
\end{aligned}
\end{equation}
One factor triple is sampled for each nine-frame clip. Pointmap targets are not
augmented.

\begin{table}[H]
  \centering
  \footnotesize
  \caption{RoboTwin optimization configuration.}
  \label{tab:robotwin-opt}
  \begin{tabular}{@{}>{\raggedright\arraybackslash}p{3.05cm}>{\raggedright\arraybackslash}p{4.25cm}@{}}
    \toprule
    Item & RoboTwin 2.0 configuration \\
    \midrule
    Optimizer & AdamW \\
    AdamW betas / epsilon & \((0.9,0.95)\) / \(10^{-8}\) \\
    Backbone learning rate & \(1.0\times10^{-4}\) \\
    Action-head learning rate & \(1.0\times10^{-4}\) \\
    Weight decay & \(1.0\times10^{-2}\) \\
    LR schedule & 5\% linear warmup + cosine decay \\
    Eta min & \(1.0\times10^{-6}\) \\
    Gradient accumulation & 1 \\
    Per-GPU batch size & 16 \\
    Number of GPUs & 16 \\
    Global batch size & 256 \\
    Epochs & 15 \\
    Total optimizer steps & 32,520 \\
    Mixed precision & BF16 \\
    Distributed backend & FSDP2/HSDP, dp\_replicate=1, dp\_shard=16 \\
    Random seed & 43 \\
    \bottomrule
  \end{tabular}
\end{table}

\section{Pointmap Probing of Retained Layers}
\label{sec:pointmap-probing}

\subsection{Motivation}

We ask whether pointmap supervision makes spatial information more accessible in the representation consumed by the action head. We compare two frozen checkpoints, EdgeWAM, trained
with spatial supervision, and the Action + video checkpoint, trained without it
(denoted w/o supervision in table 6 of the main paper). Rather than probing individual backbone layers, we probe the
output action ready feature of the model's GDLM immediately before action decoder.

\subsection{Probe Training}

We use 1,500 LIBERO episodes with an episode-level split of 1,200 for training,
150 for validation, and 150 for testing. For each episode, we sample four frames at
approximately \(20\%\), \(40\%\), \(60\%\), and \(80\%\) of its temporal extent,
giving 4,800 training, 600 validation, and 600 test frame samples.

Each sampled frame is passed through the frozen action-inference path. The main
and wrist images are encoded into a \(7\times14\) token grid. The 16 video-DiT
blocks are then processed by GDLM and the output is
\[
  \mathbf{z}\in\mathbb{R}^{8\times1024},
\]
where the first dimension contains the eight action-horizon queries. This is
the exact action ready feature consumed by action decoder. 

We use the same pointmap targets as the main paper, aligned to the corresponding
\(7\times7\) token grid. Tokens without valid depth are masked out. A single
linear projection, shared across horizons, maps each fused feature to the
49 XYZ points:
\[
  \widehat{\mathbf{y}}
  =
  \mathbf{W}
  \frac{\mathbf{z}-\boldsymbol{\mu}}{\boldsymbol{\sigma}}
  +
  \mathbf{b},
\qquad
  \widehat{\mathbf{y}}\in\mathbb{R}^{8\times49\times3}.
\]

The probe is optimized with a validity-masked \(L_1\) loss using AdamW,
learning rate \(10^{-3}\), weight decay \(10^{-4}\), batch size 64 frame samples,
gradient clipping 5.0, and a cosine schedule. We train for 20 epochs,
corresponding to 75 steps per epoch and 1,500 optimizer steps per checkpoint.
The probe seed is 42, and the checkpoint with the lowest validation MAE is
evaluated on the test split.

\subsection{Results}

\begin{figure}[H]
  \centering
  \includegraphics[width=\linewidth]{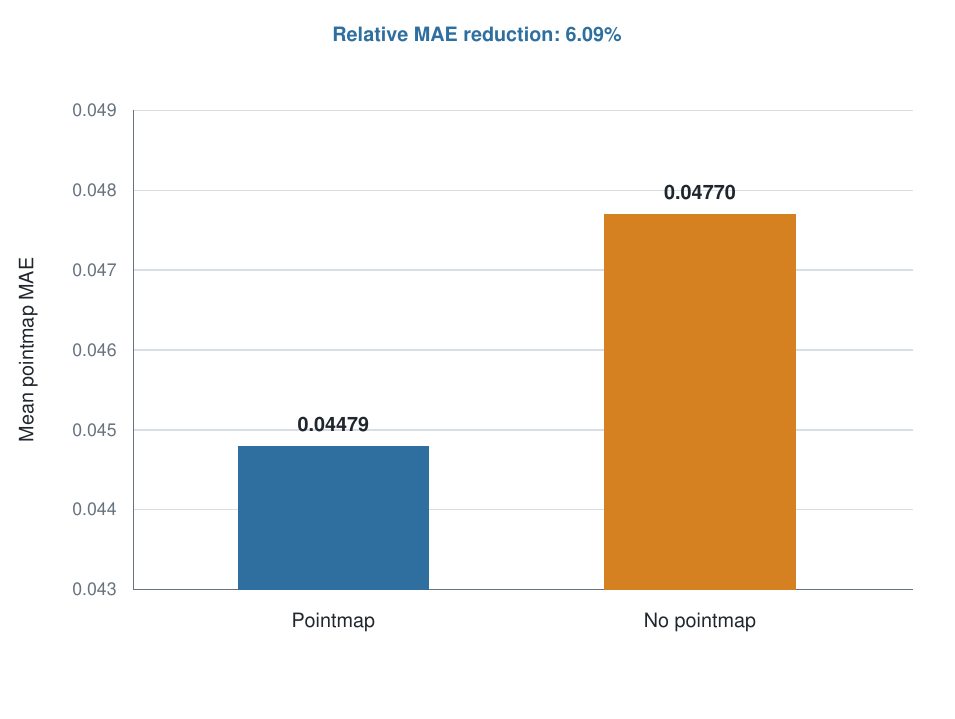}
  \caption{Overall pointmap reconstruction MAE. Blue
  denotes EdgeWAM and orange the matched Action + video checkpoint.}
  \label{fig:k4-global-probe}
\end{figure}

Figure~\ref{fig:k4-global-probe} compares the overall pointmap reconstruction MAE
of EdgeWAM and Action + video. EdgeWAM reduces the mean MAE from 0.04770 to
0.04479, a relative reduction of \textbf{6.09\%}.
These results show that spatial supervision causes the action ready feature to contain more spatial
information. Combined with the ablation results, where adding spatial
supervision improves action success, this indicates that the action path is
encouraged to exploit this information and thereby improve action performance.

\section{Edge Device Acceleration}
\label{sec:edge-acceleration}

\subsection{Experimental Protocol}

This section describes the runtime optimizations used to accelerate the visual
encoder and policy core of EdgeWAM on an NVIDIA Jetson Orin NX 16~GB. The
experiments use JetPack~6.2, CUDA~12.6, TensorRT~10.3, and the NVIDIA PyTorch~2.5
build. The device is configured in SUPER mode. Only the VAE encoder is
accelerated, the VAE decoder is neither exported nor executed.

The evaluated inference contract is fixed throughout the experiments. Following
the RoboTwin 2.0 configuration, we assemble a three-view observation into a
composite image of shape \([1,3,384,320]\). The encoder input and
output are
\begin{equation}
  \mathrm{video}\in\mathbb{R}^{1\times 3\times 1\times 384\times 320},
  z_0\in\mathbb{R}^{1\times 48\times 1\times 24\times 20}.
\end{equation}
The policy predicts an action tensor
of shape \([1,32,14]\).

\textbf{Baseline.} For fairness, the $\pi_{0.5}$ baseline is deployed with TensorRT FP16 and
CUDA Graph reuse, using the same action chunk size of 32 and the same three-view
image input. 

Latency is measured as the mean over 200 runs after 10 warm-up iterations.
Table~\ref{tab:edgewam-cumulative} reports the cumulative latency of the deployment
optimizations. The BF16 eager baseline is 247.8~ms. PyTorch CUDA Graph, the
TensorRT FP16 VAE, and the single-frame 2D VAE reduce it to 241.6, 203.8, and
161.8~ms, respectively. The TensorRT FP16 core without graph capture reaches
125.9~ms, and full-pipeline CUDA Graph capture reaches 122.0~ms.

\begin{table}[h]
  \centering
  \small
  \caption{Sequential, cumulative latency of the EdgeWAM optimizations. The values
  are means over 200 runs after 10 warm-up iterations on the Jetson Orin NX.}
  \label{tab:edgewam-cumulative}
  \resizebox{\columnwidth}{!}{%
  \begin{tabular}{@{}lccc@{}}
    \toprule
    Configuration & VAE encoder & Core runtime & Latency \\
    \midrule
    BF16 eager baseline & PyTorch & PyTorch eager & 247.8\ms \\
    + Pytorch CUDA Graph & PyTorch & PyTorch + graph & 241.6\ms \\
    + TensorRT FP16 VAE encoder & TensorRT & PyTorch + graph & 203.8\ms \\
    + single-frame 2D VAE & TensorRT & PyTorch + graph & 161.8\ms \\
    + TensorRT FP16 core, graph disabled & TensorRT & TensorRT eager & 125.9\ms \\
    + full-pipeline CUDA Graph & TensorRT & TensorRT graph & \textbf{122.0\ms} \\
    \bottomrule
  \end{tabular}}
\end{table}

\subsection{VAE Encoder Conversion to TensorRT FP16}

We convert only the encoder of the Wan2.2 VAE. The PyTorch encoder is exported to
ONNX with a fixed input shape \([1,3,1,384,320]\). The ONNX graph is compiled with
TensorRT using FP16 tensor cores.

The fixed-shape contract lets TensorRT select static kernels, fuse operators, and
avoid dynamic-shape bookkeeping; numerically sensitive operations may remain in
FP32.

\subsection{Single-Frame 2D VAE Specialization}

Although the VAE is originally implemented with causal 3D convolutions, inference
in EdgeWAM uses exactly one temporal frame. Let a causal convolution have weight
\begin{equation}
  W\in\mathbb{R}^{C_{\mathrm{out}}\times C_{\mathrm{in}}
  \times 3_t\times 3_h\times 3_w},
\end{equation}
and let left temporal padding place two zero frames before the single valid frame.
The temporal convolution window for the valid output position then contains only
the current frame, corresponding to the last temporal kernel slice. Hence, for
$T=1$,
\begin{equation}
\begin{gathered}
  W_{2D} = W[:,:,-1,:,:],\\
  \operatorname{Conv3d}(T=1) \equiv \operatorname{Conv2d}(W_{2D}).
\end{gathered}
\end{equation}

In total, 25 executed Conv3d layers are folded to Conv2d, so the ONNX graph and
TensorRT engine contain no unnecessary temporal kernel dimension. This reduces
full-pipeline latency from 203.8\ms{} to 161.8\ms{}, a 42.0\ms{} (20.6\%) reduction.
\subsection{TensorRT FP16 Policy Core}

The policy core contains the 16 retained Wan2.2 blocks, the GDLM mixer, and the
action decoder. Exporting it as one TensorRT plan exceeds builder memory on the
16\,GB Orin, so we split it at block boundaries into six fixed-shape components:
\begin{center}
\footnotesize
\begin{tabular}{@{}ll@{}}
  \toprule
  Component & Contents \\
  \midrule
  \texttt{pre} & latent/context preprocessing and RoPE preparation \\
  \texttt{blocks\_00\_03} & transformer blocks 0--3 \\
  \texttt{blocks\_04\_07} & transformer blocks 4--7 \\
  \texttt{blocks\_08\_11} & transformer blocks 8--11 \\
  \texttt{blocks\_12\_15} & transformer blocks 12--15 \\
  \texttt{post} & GDLM and final kinematics-aware action MLP \\
  \bottomrule
\end{tabular}
\end{center}

Each component is exported with fixed-shape tensors and compiled with TensorRT
FP16. The block engines expose all 16 hidden outputs required by the GDLM mixer.
The final post-processing engine takes these 16 hidden states and implements GDLM and the action decoder.

In eager execution the six engines run sequentially; with CUDA Graph capture they
replay as one graph.

In the experiment, replacing the PyTorch core with the six TensorRT
components and temporarily disabling graph capture changes the pipeline latency
from 161.8\ms{} to 125.9\ms.

\subsection{Full-Pipeline CUDA Graph Reuse}



CUDA Graph reuse replays pre-captured TensorRT sequences with fixed memory
addresses. After warm-up, we capture a full-pipeline graph spanning the VAE
encoder, the six policy-core engines, and the action output.

At inference, the composite input tensor is copied into the static VAE buffer and
the graph is replayed, removing repeated Python dispatch, explicit stream-ordering
overhead, engine launches, the VAE-to-core handoff, and per-engine synchronization.
Graph replay reduces the measured mean latency from \(125.9\ms\) to \(122.0\ms\).
\section{Per-Task Results}
\label{sec:per-task}

\subsection{LIBERO}

Table~\ref{tab:libero-per-task} reports the success rates on the 40 LIBERO subtasks
from the Spatial, Object, Goal, and Long suites. Each suite contains ten tasks
indexed from 0 to 9, and each task is evaluated with 50 trials. The final column
reports the average over the ten tasks in each suite. EdgeWAM averages 98.9\% across
the four suites.

\subsection{RoboTwin 2.0}

Table~\ref{tab:robotwin-per-task} reports the success rates on all 50 RoboTwin 2.0
C2C tasks. Each task is evaluated with 100 trials, and the final row reports the
average over all 50 tasks. EdgeWAM averages 80.4\%.

\begin{strip}
  \centering
  \footnotesize
  \captionof{table}{Per-task success rates (\%) on LIBERO. Each suite contains ten tasks;
  each task is evaluated with 50 rollouts.}
  \label{tab:libero-per-task}
  \setlength{\tabcolsep}{4pt}
  \begin{tabular*}{\textwidth}{@{\extracolsep{\fill}}l*{10}{c}c@{}}
    \toprule
    Suite & 0 & 1 & 2 & 3 & 4 & 5 & 6 & 7 & 8 & 9 & Avg. \\
    \midrule
    Spatial & 100.0 & 100.0 & 100.0 & 98.0 & 98.0 & 96.0 & 100.0 & 100.0 & 100.0 & 100.0 & 99.2 \\
    Object  & 98.0 & 100.0 & 100.0 & 98.0 & 100.0 & 98.0 & 98.0 & 100.0 & 100.0 & 100.0 & 99.2 \\
    Goal    & 98.0 & 100.0 & 94.0 & 98.0 & 100.0 & 100.0 & 100.0 & 100.0 & 100.0 & 94.0 & 98.4 \\
    Long    & 98.0 & 100.0 & 100.0 & 96.0 & 100.0 & 100.0 & 96.0 & 100.0 & 100.0 & 96.0 & 98.6 \\
    \bottomrule
  \end{tabular*}
\end{strip}

\begin{strip}
  \centering
  \scriptsize
  \captionof{table}{Per-task success rates (\%) on RoboTwin 2.0 C2C. Each task is evaluated
  with 100 rollouts.}
  \label{tab:robotwin-per-task}
  \setlength{\tabcolsep}{5pt}
  \renewcommand{\arraystretch}{0.94}
  \begin{tabular*}{\textwidth}{@{\extracolsep{\fill}}lc@{\hspace{18pt}}lc@{}}
    \toprule
    Task & EdgeWAM & Task & EdgeWAM \\
    \midrule
    Adjust Bottle             & 97  & Place Can Basket          & 61  \\
    Beat Block Hammer         & 89  & Place Cans Plasticbox     & 95  \\
    Blocks Ranking RGB        & 95  & Place Container Plate     & 99  \\
    Blocks Ranking Size       & 53  & Place Dual Shoes          & 70  \\
    Click Alarmclock          & 99  & Place Empty Cup           & 96  \\
    Click Bell                & 96  & Place Fan                 & 69  \\
    Dump Bin Bigbin           & 92  & Place Mouse Pad           & 64  \\
    Grab Roller               & 100 & Place Object Basket       & 91  \\
    Handover Block            & 96  & Place Object Scale        & 85  \\
    Handover Mic              & 98  & Place Object Stand        & 81  \\
    Hanging Mug               & 45  & Place Phone Stand         & 89  \\
    Lift Pot                  & 92  & Place Shoe                & 80  \\
    Move Can Pot              & 68  & Press Stapler             & 88  \\
    Move Pillbottle Pad       & 80  & Put Bottles Dustbin       & 57  \\
    Move Playingcard Away     & 95  & Put Object Cabinet        & 77  \\
    Move Stapler Pad          & 58  & Rotate QRcode             & 90  \\
    Open Laptop               & 87  & Scan Object               & 75  \\
    Open Microwave            & 19  & Shake Bottle              & 100 \\
    Pick Diverse Bottles      & 50  & Shake Bottle Horizontally & 100 \\
    Pick Dual Bottles         & 90  & Stack Blocks Three        & 67  \\
    Place A2B Left            & 64  & Stack Blocks Two          & 95  \\
    Place A2B Right           & 68  & Stack Bowls Three         & 77  \\
    Place Bread Basket        & 86  & Stack Bowls Two           & 95  \\
    Place Bread Skillet       & 96  & Stamp Seal                & 64  \\
    Place Burger Fries        & 95  & Turn Switch               & 49  \\
    \midrule
    \multicolumn{3}{@{}l}{\textbf{Average}} & \textbf{80.4} \\
    \bottomrule
  \end{tabular*}
\end{strip}

\clearpage

{
\small
\bibliographystyle{ieeenat_fullname}
\bibliography{refs}
}

\end{document}